\documentclass[sigconf, 9pt]{acmart}

\usepackage{amsmath,amsfonts}
\usepackage{array}
\usepackage{textcomp}
\usepackage{url}
\usepackage{verbatim}
\usepackage{graphicx}
\usepackage{balance}

\usepackage[ruled, vlined, linesnumbered]{algorithm2e}
\usepackage{xcolor}
\usepackage{subcaption}
\usepackage{multirow}
\usepackage{multicol}
\usepackage[font={small}]{caption}
\usepackage{enumitem}
\AtBeginDocument{%
  }

\setcopyright{acmlicensed}

\copyrightyear{2026}
\acmYear{2026}
\setcopyright{cc}
\setcctype{by}
\acmConference[ICCAD '26]{IEEE/ACM International Conference on Computer-Aided Design}{November 08--12, 2026}{San Jose, CA, USA}
\acmBooktitle{IEEE/ACM International Conference on Computer-Aided Design (ICCAD '26), November 08--12, 2026, San Jose, CA, USA}
\acmDOI{10.1145/3831252.3834245}
\acmISBN{979-8-4007-2873-0/2026/11}

\fancypagestyle{arxivfirstpage}{
    \fancyhf{}

    \fancyfoot[C]{\small
        Author's accepted manuscript.
        Presented at ICCAD 2026.}
}

\begin{document}

\title{Towards GNN-Based Reverse Engineering of \\Large Gate-Level Netlists}

\author{Guangwei Zhao}
\orcid{0009-0001-3196-4326}
\affiliation{%
  \institution{University of Texas at Dallas}
  \city{Richardson, Texas}
  \country{USA}}
\email{guangwei.zhao@utdallas.edu}

\author{Shakil Ahmed}
\orcid{0009-0007-8142-7370}
\affiliation{%
  \institution{University of Texas at Dallas}
  \city{Richardson, Texas}
  \country{USA}}
\email{shakil.ahmed@utdallas.edu}

\author{Kaveh Shamsi}
\orcid{0000-0002-9952-4597}
\affiliation{%
  \institution{Auburn University}
  \city{Auburn, Alabama}
  \country{USA}}
\email{kaveh.shamsi@auburn.edu}

\begin{abstract}

Graph neural networks (GNNs) have shown success in gate-level reverse engineering (RE), i.e. finding small adders/multipliers/comparators in gate-level netlists. In this paper, we show for the first time that these baseline methods fail to scale to large processor-scale designs with higher-level class labels. For a CPU gate-level netlist, architectural labels such as fetch, decode, execute, and load-store units depend on long-range structure that is only weakly reflected in local gate neighborhoods. Flat message passing therefore underperforms, even when directional signal flow is modeled explicitly. This paper proposes and experiments with various ways to improve large-scale GNN-based RE. First, we use a directional Graph U-Net with a wide hidden dimension. Second, we use graph layout-derived positional features using an off-the-shelf graph layout tool and our own proposed fast structural layout procedure that places nodes using distances to a small anchor set chosen from the graph itself. Third, we introduce a circuit-aware pooling procedure that contracts combinational regions into supernodes before graph learning, producing a much smaller supergraph while preserving directed inter-region dependencies. We evaluate these ideas on three synthesized processor cores with graph sizes ranging from roughly 55K to $\sim$1M graph nodes. On our out-of-order core with $\sim$1M nodes we were able to increase accuracy from 24\% to 97\%. Our circuit-aware pooling approach reduces the learning runtime by 57$\times$ on the large core without significant loss in accuracy.

\end{abstract}






\maketitle
\thispagestyle{arxivfirstpage}

% \maketitle

\section{Introduction}

Gate-level reverse engineering (RE) \cite{alrahis2021gnn,LGSW13,gascon2014template,xu2026review} seeks to recover high-level design structure from low-level netlists. Recent work has shown that graph neural networks (GNNs), which are neural models that use message passing at the graph level to label nodes or graphs, can be used towards this end. This involves creating synthetic datasets of arithmetic or logical operators, and training GNNs to label the nodes with different operator labels. This can achieve accuracies of above 95\% on netlists with a couple of thousand gates detecting addition/multiplication/comparison/etc. \cite{alrahis2021gnn,zhao2022graph,li2025dagnn}. 

An important question is whether these methods can scale to larger designs with higher-level operator definitions. A modern synthesized processor, for instance, contains tens or hundreds of thousands of primitive cells, deep sequential structure, and long-range dependencies between datapath and control logic. The reverse-engineering target is also different: instead of recovering small local operators, one would like to identify large architectural regions such as fetch, decode, execute, register-read, and load-store subsystems which may have many smaller operators inside. On flattened gate graphs, these labels may only weakly align with local connectivity. Gates from the same subsystem may be far apart in graph distance, while gates from different subsystems may be directly adjacent through glue logic or pipeline interfaces.

In this paper, we focus on this large-scale GNN-based RE problem. We deliver the following contributions that are novel to the best of our knowledge:

\begin{figure*}[!t]
    \centering
    \includegraphics[width=0.98\linewidth]{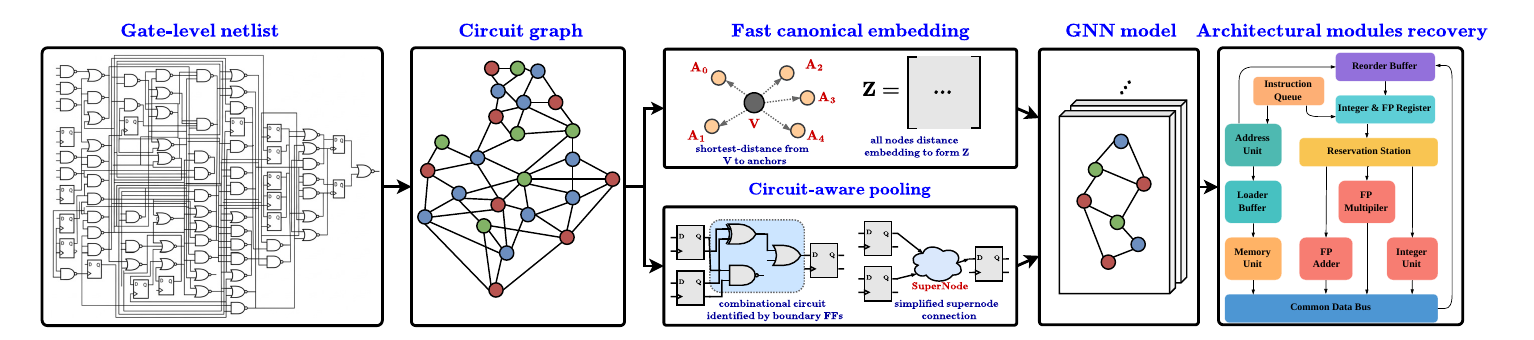}
    \vspace{-0.1in}
    \caption{Overall gate-level reverse-engineering flow. A synthesized netlist is converted to a directed circuit graph, optionally augmented with layout-derived coordinates or circuit-aware pooling, and then processed by a directional GNN for node labeling.}
    \vspace{-0.1in}
    \label{fig:flow_cpure}
\end{figure*}

\begin{itemize}[topsep=1pt, leftmargin=10pt, label=-]
    \item We synthesize several large processor designs ranging from 55K to 3.2M graph nodes, where the reverse-engineering task is labeling architectural regions such as fetch, decode, execute, etc.
    
    \item We show for the first time how baseline GNN-based operator detection with shallow (3-layer) and narrow (128 hidden dimensions) standard graph convolutional networks (GCNs) which perform well on small operator detection, fail on module identification on these larger design graphs, achieving no better than 25\% on our 935K node core. 

    \item We propose a directional Graph U-Net \cite{gao2019graph} to help with the model's receptive field. We show that wide Graph U-Nets can improve performance on the large scale RE tasks.

    \item We use graph layout to augment the input graph data with more global positioning information. We used an off-the-shelf graph layout algorithm (FMMM) \cite{chimani2013open} but found it slow and too sensitive to node ordering. We propose a new fast graph layout procedure that is more resistant to node ordering. We showcase how this layout augmentation helps improve GNN performance on large scale RE tasks.
    
    \item We propose and evaluate two circuit-pooling procedures. These are classical algorithms that take a large gate-level netlist, and convert it to a smaller graph by merging certain parts of combinational logic into supernodes that the GNN is trained on instead. We develop procedures for measuring how much a particular pooling can harm training accuracy, and find that our less aggressive pooling method which pools disjoint combinational logic partitions can preserve more than 98\% of labeling accuracy. Training on these pooled graphs allowed a 57$\times$ improvement in training epoch time on the large core. 

    \item We evaluate transfer learning where a model trained on one large design is tested on a structurally rewritten processor or processor with different architectural parameters. We observe strong transfer learning despite a slight reduction in accuracy.
    
    \item We evaluate our flow on traditional small circuit operator detection RE tasks and find no degradation in accuracy, and an improvement in many cases. Figure \ref{fig:flow_cpure} shows the overall flow.
\end{itemize}

The rest of this paper is organized as follows. Section \ref{sec:prelim} reviews background and related work. Section \ref{sec:method} presents the proposed models, layout and pooling methods. Section \ref{sec:exp} reports the experimental results. Section \ref{sec:conc} concludes the paper.

\vspace{-0.1in}
\section{Preliminaries and Related Work}\label{sec:prelim}
\textbf{Graph Neural Networks (GNNs)}. Graph neural networks \cite{ju2024survey,shehzad2024graph} are a class of neural models that can operate directly on graph data. Almost all GNNs use a message-passing framework, where an initial feature vector encoding $h^0_v$ of each node $v$ is iteratively updated using the encodings of its neighbors
$N(v)$: $h^{(\ell+1)}_v = U(h^{(\ell)}_v, S(P(h^{(\ell)}_u)\\|u\in N(v)))$ where the update $U$, aggregate $S$, and projection $P$ functions can have learnable parameters. Graph convolutional networks (GCN) \cite{kipf2016semi,zhang2019graph} use multilayer perceptrons (MLPs) as $P$ and $U$ and a node degree-weighted sum as $S$. Graph attention networks (GAT) \cite{velivckovic2017graph,liu2022graph} use attention over the neighbors as the aggregate function. Graph transformers \cite{shehzad2024graph} use graph spatial and positional encodings along with higher-level attention mechanisms for learning. $L$ GNN layers correspond to $L$ iterative applications of the update to each node. The final node encodings $h^{(L)}$ can be used for node-level classification and regression with output layers. Graph-level learning can be done by applying a global aggregation function over the nodes to obtain a graph-level representation.

\textbf{GNN-based Gate-level Reverse Engineering}. The gate-level RE threat model assumes a reverse-engineer who has the gate-level netlist of a design synthesized using a potentially unknown synthesis flow from some higher-level abstraction. Given a corpus of example netlists with known gate-level memberships in the higher-level operators, the reverse-engineer can train a GNN to label the nodes, then use this trained GNN against the target netlist.
This was first shown in \cite{alrahis2021gnn} to work well (above 95\% accuracy) for relatively small hand-crafted operator networks. These are networks containing adders/multipliers/comparators/etc. Since then, related work has explored automatic dataset generation, improving the GNN's resiliency to functionality-preserving circuit rewriting using more functional node features and training on rewritten circuits \cite{zhao2022graph}, directional GNNs that unlike baseline GNNs can capture the inherent directionality of logic circuits \cite{li2025dagnn}, contrastive learning \cite{li2025dagnn} and adversarial rewriting to thwart GNN-based RE \cite{gohil2024attackgnn,zhao2024adversarial}. To the best of our knowledge, none of these works target the high-level architectural labeling of large designs such as processors that we explore in this work.

\section{GNN-based Gate-level Reverse Engineering of (Larger) Circuits} \label{sec:method}

\subsection{Theoretical Motivation}

For an $L$-layer GNN, the hidden state of a node $v$ after $L$ rounds $h^{(L)}_v$ and the predicted label $\hat{o}_v$ is a function only of the rooted $L$-hop neighborhood around $v$. Two nodes whose $L$-hop neighborhoods are structurally and featurally indistinguishable to the model must therefore receive the same prediction.

This locality assumption is often adequate for operator detection, where the target class is represented by a local compact pattern. It is much less adequate for processor-scale architectural labeling. Consider the case of two similarly structured adders, one appearing in the program-counter logic, another appearing in the ALU of the processor. A GNN that is only able to capture local structure may not be able to distinguish these two adders, unless its receptive field is able to capture the long-range dependencies that connect the first adder to the fetch/decode logic and the second adder to the execute logic. But deeper standard GCNs run into over-smoothing and vanishing gradient issues. This motivates our use of Graph U-Nets and layout features to help with long-range dependencies.

The second challenge with large circuits is the size of the computation graph. A large message-passing radius can lead to an explosion in the number of nodes involved in the computation. Additionally, the classes themselves may be defined at a higher level of abstraction than individual gates, so that the internal combinational detail of each subsystem is not necessary for architectural labeling. This motivates the use of the circuit graph pooling techniques that we propose to reduce the graph size while preserving inter-region dependencies. Our experimental results validate that for our large processor benchmarks this is indeed the case, where a reduction of the graph size via pooling by a factor of an order of magnitude or more can be achieved with minimal loss in labeling accuracy.

\begin{figure*}[t]
    \centering
    \includegraphics[width=\textwidth]{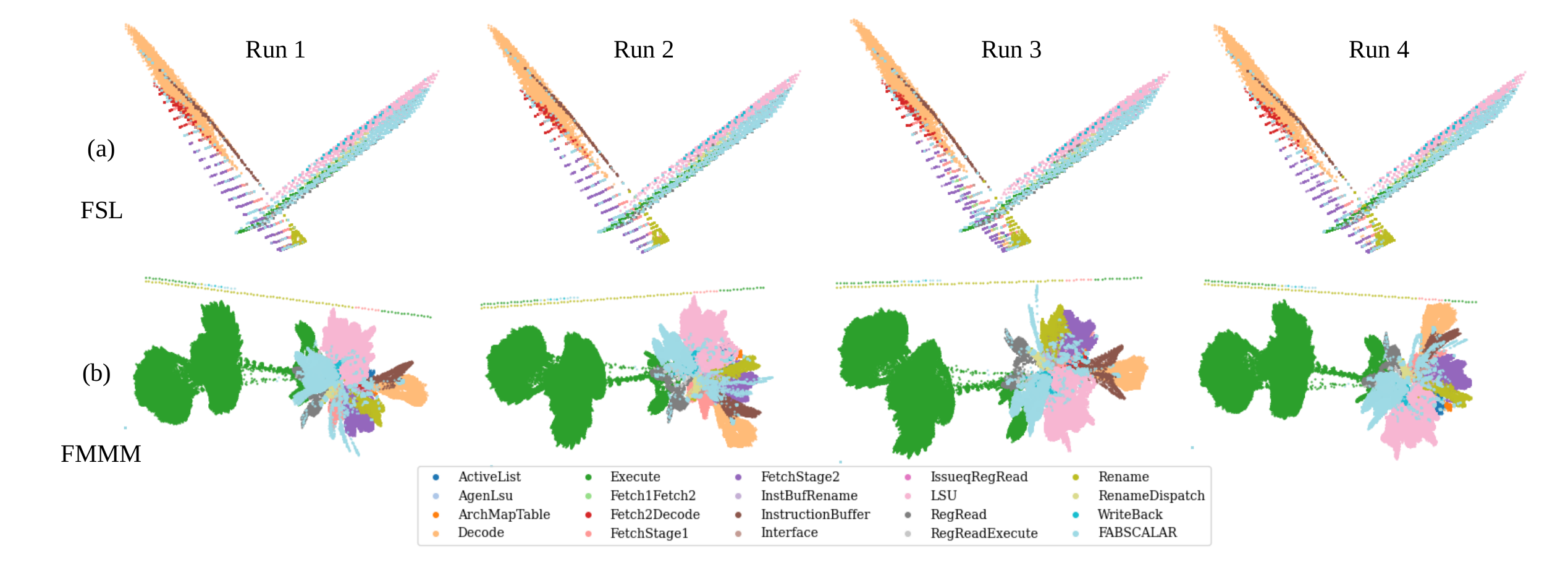}
    \vspace{-0.3in}
    \caption{(a) 4 FSL layout runs of 1M node FabScalar1 core, (b) 4 FMMM runs. FSL is more resistant to node ordering, and produces a more consistent layout.}
    \label{fig:fsl_v_fmmm}
    \vspace{-0.1in}
\end{figure*}

\subsection{Circuit Graph Construction and Baseline Feature Encoding}

We represent a gate-level netlist as a directed graph $G = (V, E)$, where each node $v \in V$ corresponds to a logic gate or a wire and each directed edge $(u, v) \in E$ represents signal flow from the output of gate/wire $u$ to an input of wire/gate $v$. This directed representation preserves the causal semantics of digital circuits but also introduces challenges for GNNs, which are often designed for undirected graphs. We therefore use directional GNN architectures that can capture the inherent directionality of logic circuits, as proposed in \cite{li2025dagnn}.

\textbf{Baseline Graph Features}.
Each node $v$ is initialized with a feature vector $h^{0}_v$ that at baseline encodes local gate-level information. Following prior GNN-based reverse-engineering work, we include a one-hot encoding of the gate type via cell names from the NanGate45nm standard cell library \cite{nangate45nm} that the core is synthesized down to (e.g., \texttt{NAND4\_X1, INV\_X2, ...}) as part of the baseline node feature for gates. Wires are captured by a special \texttt{WIRE} function type in this scheme. Since both wires and gates are captured as nodes this can result in twice as many nodes as there are primitive gates in the circuit.

Our cores have many memory arrays. These include different types of multi-read/write-port SRAM arrays and CAMs. These arrays are mapped to layout primitives in the final design, hence at the gate-level netlist, we represent them as black-box supernodes with each memory port count and dimension creating its unique one-hot encoding position. The baseline node features will therefore have dimensionality equal to the total number of unique standard cells in the gate-level netlist, plus the total number of unique memory black-box macros. Note that during reverse engineering, memory arrays can be identified using somewhat simple graph procedures, and hence not brought to the GNN as expanded arrays for RE. 

In addition to these baseline functionality features, we also consider simple gate-neighborhood statistics. The nbr1 features append one-hop incoming and outgoing histograms of neighboring primitive-cell types, while nbr2 further includes the analogous two-hop histograms. These counts are accumulated over the directed circuit graph and transformed with $\log(1+x)$ before concatenation. Unlike the layout features introduced next, nbr1/nbr2 remain purely local structural augmentations.

\subsection{GNN Architecture}
We use a couple of directional GNN architectures:

\textbf{Basic Directional GNN (DiGNN)}. Our directional GNN baseline performs separate fanin and fanout message passing with directed degree normalization \cite{li2025dagnn}. For an edge $(u,v)\in E$, messages are scaled by
\[
\alpha_{uv}=\left(d_{\mathrm{in}}(u)\,d_{\mathrm{out}}(v)\right)^{-1/2},
\]
and combined using aggregation MLP $\Phi$ (input/output messages are projections of neighbors via MLPs $\Phi_{\mathrm{in}}$ and $\Phi_{\mathrm{out}}$ respectively):
\[
\mathbf{h}_v^{(\ell+1)}=\Phi\!\left(\mathbf{h}_v^{(\ell)},\sum_{u:(u,v)\in E}\alpha_{uv}\Phi_{\mathrm{in}}(\mathbf{h}_u^{(\ell)}),\sum_{w:(v,w)\in E}\alpha_{vw}\Phi_{\mathrm{out}}(\mathbf{h}_w^{(\ell)})\right)
\]

\textbf{Directional Graph U-Net (DiGUNet)}. We use a directional Graph U-Net architecture, which to the best of our knowledge is novel in the RE domain. It applies the same directional message-passing operation as the DiGNN above to derive $h^(\ell)_v$ starting from the original graph $G^{(0)}$. But, at each level, a learned score
$s_v^{(\ell)}=f_{\mathrm{pool}}^{(\ell)}(\mathbf{h}_v^{(\ell)})$, is computed for each node, and
the top-$k$ scoring nodes are retained while the rest are pooled away. Edges are induced among the retained nodes to form the next coarser graph $G^{(\ell+1)}$ with encodings $h^{(\ell+1)}_v$. After message passing at the coarsest scale, features are unpooled back to $G^{(0)}$ using skip connections between matching resolutions from the pooling phase. This enlarges the effective receptive field while still producing node-level predictions on the original graph. For more details on Graph U-Nets, see \cite{gao2019graph}.

\subsection{Graph Layout Features}

To incorporate global structural context, we augment each node with spatial features derived from a graph layout.

A 2D graph layout procedure is one that assigns to each node $v$ in a graph a 2D coordinate $(x_v, y_v)$. Graph layout tools are used in various applications for visualization, etc. The coordinates assigned to each node under a graph layout algorithm that takes into account the global structure of the graph can be used as a positional encoding to augment node features for GNNs. The intuition is that layout coordinates can capture large-scale organizational cues, such as clusters and long-range relationships, that are not easily inferred from local connectivity alone.

There are many layout algorithms. For the purpose of our RE tasks here, we would want layouts that are functions only of the circuit graph (and its functionality) itself. For instance, many layout procedures depend on the order in which the nodes are fed to the layout algorithm. This can lead to different coordinate assignments for the same graph under different node orderings, which can be problematic for learning. Finding a truly canonical layout that provides a one-to-one representation of graph structure is at least as hard as graph isomorphism, since graph isomorphism can be reduced to canonical layout generation and the best known general algorithm for graph isomorphism is quasipolynomial \cite{babai2016graph}. Functionally-canonical layout generation is even harder as PSPACE-hard sequential equivalence checking can reduce to it. So we utilize two (theoretically non-canonical) layout algorithms in this paper. The first is a standard off-the-shelf force-directed layout (fast multipole multilevel method, FMMM) from the open source graph drawing library OGDF \cite{chimani2013open}. The second is our novel proposed procedure (denoted fast structural layout or FSL) that is more order-invariant and much faster than FMMM.

\textbf{FMMM Baseline}. Nodes are treated as repelling charged particles, and edges are modeled as springs that attract their endpoints, and the layout is derived by simulating the dynamics of this physical system until it reaches a low-energy state. FMMM is a multilevel method that coarsens the graph into a hierarchy of successively smaller graphs, computes layouts at the coarsest level, and then refines them back to the original graph. This is much more efficient than full pairwise force computation. The node order however is still a factor in the final layout, and different orderings can lead to different coordinate assignments. Figure \ref{fig:fsl_v_fmmm} shows our large core and its classes laid out four times with different node/edge orderings. As can be seen, the layout can rotate and warp in different runs.

\textbf{FSL: Fast Structural Layout}\label{subsec:FSL}.
Early experiments with FMMM and its large run-to-run variation motivated us to develop a layout derived more directly from graph structure rather than from a force-directed physical simulation. FSL assigns nearby coordinates to graph regions that occupy similar structural positions in the circuit, while being substantially more stable than a generic force-directed layout. This is due to its focus on structural features like node degree and graph distance.

Let $G=(V,E)$ denote the directed circuit graph and let $G_u$ be the corresponding undirected graph used only for distance computation. FSL selects a small anchor set $A=\{a_1,\dots,a_m\}$ by a farthest-point style procedure on $G_u$. The first anchor is chosen as the highest degree node (with some optional random perturbation), and each subsequent anchor is selected to maximize its minimum graph distance from the anchors already chosen. In idealized form this step is
\begin{equation}
a_{k+1} = \arg\max_{v\in V}\min_{a\in A_k} d_{G_u}(v,a),
\end{equation}
Tie-breaking is done via node degree, stochastic perturbations, and optional edge dropout. This is where the inevitable non-canonicity enters the polynomial-time procedure. Once the anchors are fixed, each node $v\in V$ is represented by the anchor-distance vector
\begin{equation}
\mathbf{d}(v) = \left[d_{G_u}(v,a_1), d_{G_u}(v,a_2), \dots, d_{G_u}(v,a_m)\right],
\end{equation}
where $d_{G_u}(\cdot,\cdot)$ denotes shortest-path distance in $G_u$.

These distance vectors provide a structural coordinate system: nodes that occupy similar roles in the large-scale graph have similar distance profiles to the anchor set. FSL applies principal component analysis (PCA) to reduce the distance vectors of each node to a compact two-dimensional embedding that can form the 2D coordinates of the layout. For disconnected components, the component centroids are optionally moved toward the global centroid to reduce extreme inter-component separation. The coordinates are then rotated and normalized (as described in the following subsection), and may be refined via a user-controlled number of deterministic force-directed repulsion steps.

FSL has three properties that are useful for gate-level reverse engineering. First, it is structurally grounded: the coordinates are built from graph distances to well-separated anchors that are picked by structural considerations such as degree. Second, it scales well because it requires only a small number of graph traversals (two per anchor) rather than a full force simulation. Third, it captures global structure: the coordinate of a node reflects its position relative to distant graph regions, not only its immediate neighbors. While the implementation is not perfectly canonical in the strict graph-theoretic sense, it is markedly more stable under indexing and layout variation than the FMMM baseline used in our experiments. Figure \ref{fig:fsl_v_fmmm}a shows the same large core laid out 4 times with FSL (compare to Figure \ref{fig:fsl_v_fmmm}b). Algorithm \ref{alg:fsl_alg} summarizes the procedure.

\begin{algorithm}[t]
\caption{Fast Structural Layout (FSL)}\label{alg:fsl_alg}
\KwIn{Directed circuit graph $G=(V,E)$, anchor budget $m$}
\KwOut{Two-dimensional node coordinates $\mathbf{Z}\in\mathbb{R}^{|V|\times 2}$}
Construct the undirected graph $G_u=(V,E_u)$ induced by $G$\tcp*{distances ignore edge direction}
Select anchors $A=\{a_1,\dots,a_m\}\subseteq V$ by farthest-point sampling on $G_u$\;
\For{$j\gets 1$ \KwTo $m$}{
  Compute shortest-path distances $\mathbf{d}_j(v)=d_{G_u}(v,a_j)$ for all $v\in V$\;
  Set $\mathbf{D}_{v,j}\gets \mathbf{d}_j(v)$ for all $v\in V$\tcp*{$\mathbf{D}\in\mathbb{R}^{|V|\times m}$}
}
Apply PCA to the distance vectors and retain the two leading components\;
Set $\mathbf{Z}$ to the resulting two-dimensional coordinates\;
Optionally move disconnected-component centroids toward the global centroid\;
Rotate and normalize $\mathbf{Z}$, and optionally apply deterministic repulsion refinement\;
\Return{$\mathbf{Z}$}\;
\end{algorithm}

\begin{figure*}
    \centering
    \includegraphics[width=0.98\linewidth]{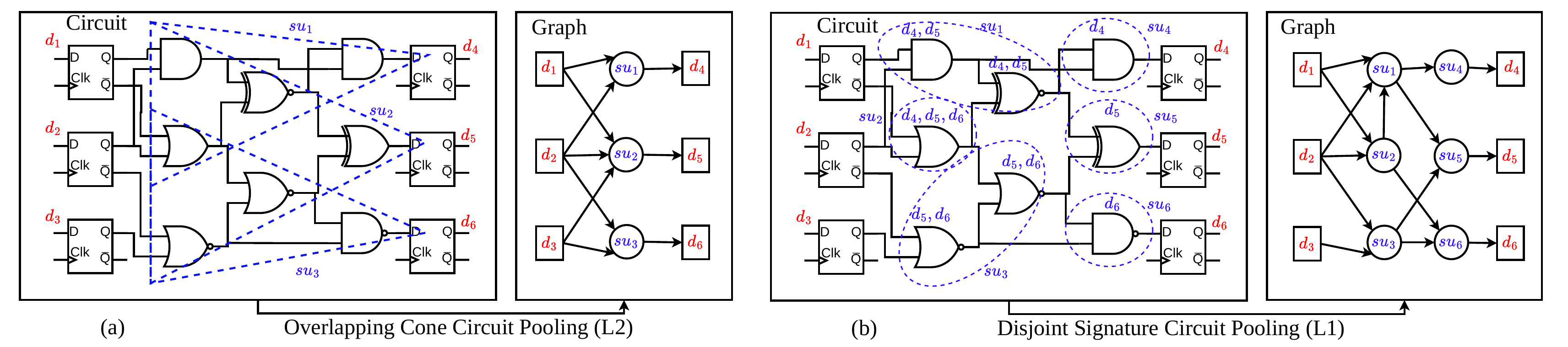}
    \vspace{-0.1in}
    \caption{(a) Cone circuit pooling (level-2): collapse all combinational cones. (b) Disjoint signature circuit pooling (level-1): pool nodes that can reach the same sequential elements and are reachable from one another.}
    \vspace{-0.1in}
    \label{fig:cpool}
\end{figure*}

\textbf{Layout Normalization and Invariance}.
Since neither of our layout procedures are graph-theoretically canonical, the final layout will differ for different node orderings. Nevertheless, repeated runs tend to preserve coarse module-level clustering even though the detailed coordinates vary. 

These order-dependent variations tend to manifest as rotations, where a general cluster corresponding to one module will have the same general shape but rotate to a different direction in the final layout in each run. 

To address these rotations and shifts, we normalize layout coordinates using a principal component analysis (PCA)-based alignment. Specifically, we compute the principal components of the set of layout coordinates $\{(x_v, y_v)\}_{v \in V}$ and rotate the coordinate system such that the first principal component (PC1) aligns with a fixed axis. This normalization ensures that the dominant structural direction of the layout is consistently oriented across different graphs and layout instances. This alignment removes the dominant global rotation of the layout and makes repeated runs comparable in a common coordinate system.

After alignment, the coordinates are translated to have zero mean and scaled to unit variance. This procedure removes dependence on absolute position, global orientation, and scale, while preserving relative spatial relationships between nodes. The layouts in Figure \ref{fig:fsl_v_fmmm} are shown after this normalization step. Without this, the dominant orientation of the FMMM layouts would vary from run to run and significantly impact the model that is operating on 2D coordinates.

\textbf{Final Node Feature Representation}.
The final feature vector for each node $v$ is formed by concatenating the baseline gate-level features with the normalized layout coordinates:$$\mathbf{h}^{(0)}_v = \left[ \mathbf{g}_v \;\big\Vert\; \hat{x}_v \;\big\Vert\; \hat{y}_v \right]$$
where $\mathbf{g}_v$ denotes the original gate-type or additional baseline encodings and $(\hat{x}_v, \hat{y}_v)$ are the normalized layout coordinates. 

During training, the GNN is trained to predict node labels from this encoding. During testing, the model will be given a new layout that is regenerated with a new ordering and random seeds. This is critical to conforming to the real RE threat model where the attacker only has access to a netlist, and can generate a new layout from it subject to the same variations.

\textbf{Layout Replication}. One method we experimented with for improving resilience to layout variation was to train the model on multiple layouts generated with different orderings and random seeds. If $N$ different layout coordinates are passed to the model by extending the node features, this will not help as the model can simply overfit to one of the coordinates to satisfy the training objective while not generalizing to other layouts. Passing the average of the $N$ layouts can also cancel out useful layout cues. Hence we instead opted to replicate the underlying circuit graph $N$ times, with each replica assigned a different layout. The random neighborhood sampling of the GNN will then force the model to learn to label nodes from various layouts improving generalization.

\vspace{-0.1in}
\subsection{Circuit-Aware Graph Pooling}\label{subsec:classical_pool}

In addition to layout augmentation, we consider an explicit circuit-aware graph coarsening step before learning. The motivation is circuit-specific: large netlists contain extensive combinational logic whose internal gate-level detail may not be necessary for architectural labeling if the surrounding sequential boundaries and inter-region dependencies are preserved. A good coarsening should therefore remove internal combinational detail while retaining higher-level architecture. 

\textbf{Learning over Pooled Circuits}. The training will now run on the pooled graph. The training objective is now labeling supernodes instead of the original nodes. During inference (the RE process) we pool the graph, perform supernode labeling, but then we need a procedure for mapping the supernode labels back to the original gate labels for the final output. Depending on the pooling method, there may be some loss of information here especially when combinational nodes from different classes are merged into the same supernode. We can measure this loss by counting how many original nodes would be mislabeled if we assigned every supernode its majority label. This gives us an oracle accuracy for the pooling method, which is the best possible accuracy we could get on the original node-labeling task if we had a perfect supernode classifier. 

We propose and explore a couple of circuit pooling methods. Our pooling starts from the primitive-instance graph and distinguishes sequential nodes from combinational nodes. Sequential elements, such as flip-flops and latches, define natural architectural boundaries because they terminate one combinational region and begin another. As such, both our pooling methods merge combinational logic while retaining sequential elements and memory black boxes. Our two methods are described in the following:

\begin{algorithm}
\caption{Disjoint Signature Pooling (Level 1)}
\KwIn{Primitive-instance graph $G$, sequential set $Q$}
\KwOut{Directed pooled graph $G_c$}
Let $C\subseteq V$ be the combinational nodes and let $Q=V\setminus C$ be the sequential nodes\;
\ForEach{$v\in C$}{
  Compute the reachable-sequential signature $\sigma(v)=\{q\in Q \mid \exists \text{ directed path } v\leadsto q\}$\;
}
\ForEach{signature $S\subseteq Q$ that occurs in $\{\sigma(v):v\in C\}$}{
  Let $C_S=\{v\in C:\sigma(v)=S\}$\;
  Form the induced undirected graph $G_S=G[C_S]_{\mathrm{undir}}$\;
  Compute connected components $\mathcal{K}_S=\mathrm{CC}(G_S)$\;
  Create one coarse node $u_K$ for each $K\in\mathcal{K}_S$ with member set $M(u_K)=K$\;
}
\ForEach{$q\in Q$}{
  Create one coarse node $u_q$ with member set $M(u_q)=\{q\}$\tcp*{preserve sequential boundaries}
}
Initialize $E_c\gets \emptyset$\;
\ForEach{$(x,y)\in E$}{
  Let $\pi(x)$ and $\pi(y)$ be the coarse nodes containing $x$ and $y$, respectively\;
  \If{$\pi(x)\neq \pi(y)$}{
    Add $(\pi(x),\pi(y))$ to $E_c$\tcp*{deduplicate coarse dependencies}
  }
}
\Return{$G_c$}\;

\end{algorithm}

\textbf{Cone Pooling (Level-2)}. A simple natural first approach is to simply collapse each combinational logic cone rooted at a flip-flop into its own supernode. This approach can result in drastic graph size reduction (hence the Level-2 denotation). However, in this approach combinational gates that belong to different cones end up being captured by multiple supernodes. We tried various label unpooling methods such as taking various weighted votes of the supernode memberships of each node. On our benchmark circuits this method achieved poor oracle accuracies (less than 50\%). 

\textbf{Disjoint Pooling (Level-1)}. A less aggressive approach: For a combinational node $v$, let: $\sigma(v) = \{\, q \in Q \mid v\ \text{has directed path to}\ q \,\}$ where $Q$ is the set of sequential nodes in the circuit. The signature $\sigma(v)$ identifies which sequential boundaries are downstream of $v$. Our disjoint pooling approach merges combinational nodes that share the same signature (with some optional user-controlled variation allowed), and that are connected in the induced undirected combinational subgraph. This results in less graph size contraction, but now the disjoint supernodes yield much better oracle accuracies (greater than 90\%) because combinational nodes that feed different sequential targets are not merged together. This further simplifies the label unpooling procedure during evaluation, as each original node is now a member of exactly one supernode, so the supernode prediction can be directly projected back to the original nodes without ambiguity. Oracle accuracy can similarly be calculated via counting how many original nodes would be mislabeled if we assigned every supernode its majority label.

\textbf{Supernode Features}. Each supernode is given a new superfeature vector: $h^{(\ell)}_{su}$. This vector includes: 1) mean of the original node features vectors. This mean naturally produces a histogram of the original gate types in the pooled region, as well as a mean 2D coordinate of the node layout positions if the augmentation was present. 2) $\log(1+|S|)$, where $|S|$ is the size of the pooled region.

\begin{table}
\centering
\footnotesize
\begin{tabular}{lrrrr}
\hline\hline
Core & Graph Nodes & Edges & Primitive Gates & Classes \\
\hline
Ibex & 54,952 & 73662 & 20,747 & 9 \\
BiRISC-V & 211,753 & 359,770 & 99,728 & 7 \\
FabScalar1 & 934,644 & 1,298,347 & 454,314 & 20 \\
FabScalar2 & 1,027,745 & 1,422,855 & 497,527 & 20 \\
FabScalar3 & 1,080,882 & 1,513,956 & 524,348 & 20 \\
FabScalar4 & 1,399,128 & 1,962,627 & 677,519 & 20 \\
FabScalar5 & 3,277,269 & 4,662,586 & 1,601,172 & 20 \\
FabScalar6 & 725,250 & 1,007,965 & 353,040 & 20 \\
FabScalar7 & 911,650 & 1,267,554 & 443,635 & 20 \\

\hline
\multicolumn{5}{l}{\textit{Representative class distribution by graph-node share (\%)}} \\
\hline
Ibex & \multicolumn{4}{l}{EX (35.5), CSR (29.3), ID (13.5)} \\
 & \multicolumn{4}{l}{IF (9.1), TOP (6.4), LSU (3.1)} \\
 & \multicolumn{4}{l}{CTRL (2.6), WB (0.6), AUX (0.0)} \\
BiRISC-V & \multicolumn{4}{l}{FRONTEND (39.7), EXEC\_MULDIV (19.1), REGFILE (12.0)} \\
 & \multicolumn{4}{l}{CTRL (11.8), EXEC\_INT (10.6), ISSUE (4.6)} \\
 & \multicolumn{4}{l}{LSU (2.2)} \\
FabScalar1 & \multicolumn{4}{l}{Execute (40.2), LSU (19.8), Decode (14.2)} \\
 & \multicolumn{4}{l}{FABSCALAR (7.1), FetchStage2 (5.6), FetchStage1 (3.4)} \\
 & \multicolumn{4}{l}{RegRead (2.7), RegReadExecute (0.9), RenameDispatch (0.8)} \\
 & \multicolumn{4}{l}{Fetch2Decode (0.8), IssueqRegRead (0.8), Rename (0.8)} \\
 & \multicolumn{4}{l}{InstBufRename (0.7), WriteBack (0.6), Fetch1Fetch2 (0.6)} \\
 & \multicolumn{4}{l}{ActiveList (0.4), InstructionBuffer (0.3), Interface (0.2)} \\
 & \multicolumn{4}{l}{AgenLsu (0.2), ArchMapTable (0.1)} \\
\hline\hline\hline
\end{tabular}
\caption{Benchmark summary for the evaluated processor cores. The upper block reports total flattened graph size, primitive-gate count, and class count. The lower block summarizes the dominant class shares. FabScalar2--7 use the same 20 classes as FabScalar1.}
\label{tab:core_class_counts}\vspace{-0.3in}
\end{table}

\begin{table}
\centering
\footnotesize
\begin{tabular}{lrr}
\hline\hline
Arch & Layers / Width & Parameters \\
\hline
DiGNN & $5 / 128$ & $0.171$M \\
DiGNN & $5 / 1526$ & $23.53$--$23.55$M \\
DiGUNet & $3 / 128$ & $0.402$M \\
DiGUNet & $3 / 1526$ & $55.99$--$56.18$M \\
DiGUNet & $4 / 128$ & $0.534$M \\
DiGUNet & $4 / 1526$ & $74.63$--$74.82$M \\
DiGUNet & $5 / 128$ & $0.666$--$0.682$M \\
DiGUNet & $5 / 256$ & $2.644$M \\
\hline
\hline\hline
\end{tabular}
\caption{Parameter counts for all distinct model configurations in the experiments. Counts vary slightly due to cell/black-box and node feature configuration variations.}
\label{tab:model_sizes}\vspace{-0.4in}
\end{table}

\begin{table*}
\centering
\footnotesize
\begin{tabular}{llrrrrrrrrrr}
\hline\hline
Core & Pool & Raw Gates & Super & Red. & Oracle & Oracle s & Sq. & Raw Ep s & Pool Ep s & Train$\times$ & Pool s \\
\hline
Ibex & L1 & 20,747 & 3,640 & 5.7 & 0.942 & 0.039 & 5.8\% & 1.328 & 0.197 & 6.8 & 1.303 \\
 & L2 &  & 1,921 & 10.8 & 0.414 & 0.480 & 58.6\% &  & 0.143 & 9.3 & 0.813 \\
\hline
BiRISC-V & L1 & 99,728 & 26,080 & 3.8 & 0.980 & 0.117 & 2.0\% & 5.932 & 1.618 & 3.7 & 8.438 \\
 & L2 &  & 14,458 & 6.9 & 0.639 & 3.446 & 36.1\% &  & 0.539 & 11.0 & 3.693 \\
\hline
FabScalar1 & L1 & 454,314 & 34,088 & 13.3 & 0.991 & 1.268 & 0.9\% & 77.713 & 1.360 & 57.2 & 21.320 \\
 & L2 &  & 25,687 & 17.7 & 0.234 & 6.039 & 76.6\% &  & 0.581 & 133.8 & 6.663 \\
\hline
\hline\hline
\end{tabular}
\caption{Pooling-analysis. ``Raw Gates'' is the primitive-instance count before pooling, ``Super'' is the pooled supernode count, and ``Red.'' is the gate-to-supernode reduction factor. ``Oracle'' is oracle primitive-level micro-accuracy under majority-label projection, ``Oracle s'' is the runtime for that oracle calculation, and ``Sq.'' (squish) is the fraction of primitive instances whose labels are lost under that projection. ``Raw Ep s'' is the unpooled DiGUNet-1526 epoch time, ``Pool Ep s'' is mean epoch training time for the pooled variant, ``Train$\times$'' is the raw-to-pooled epoch-time speedup, and ``Pool s'' is measured pooled-graph construction time excluding oracle/squish characterization. }
\label{tab:pooling_stats}\vspace{-0.3in}
\end{table*}

\begin{figure*}[t]
    \centering
    \includegraphics[width=\textwidth]{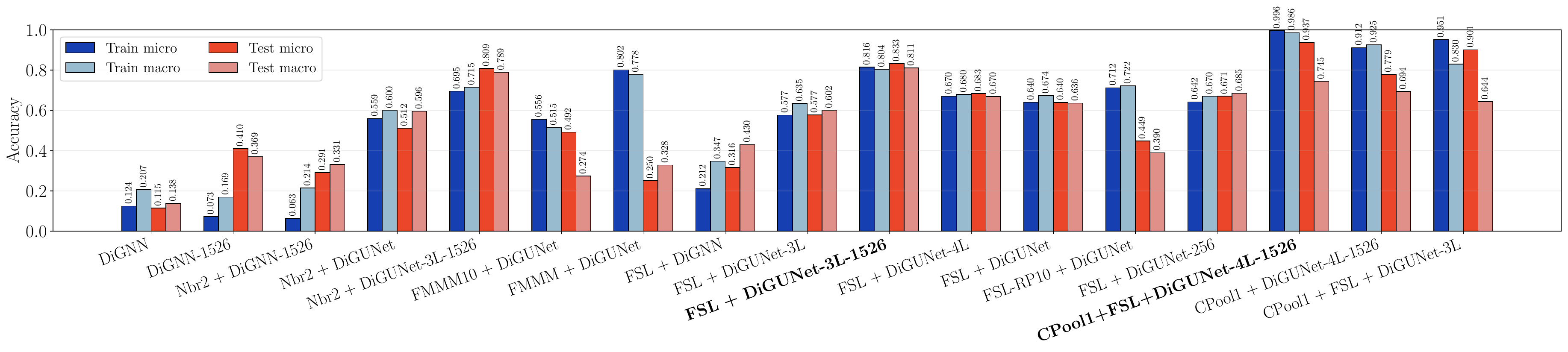}
    \vspace{-0.35in}
    \caption{Node accuracies for different configurations on the Ibex core. ``FMMM10'' is 10 replicated layouts. ``CPool1'' is level-1 circuit pooling. DiGUNet/DiGNN models without ``-XL'' layer count are 5-layer, without the ``-D'' dimension have 128-hidden dimensions.}
    \label{fig:ibex_lsre_bar}
    \vspace{-0.1in}
\end{figure*}

\begin{figure*}[t]
    \centering
    \includegraphics[width=\textwidth]{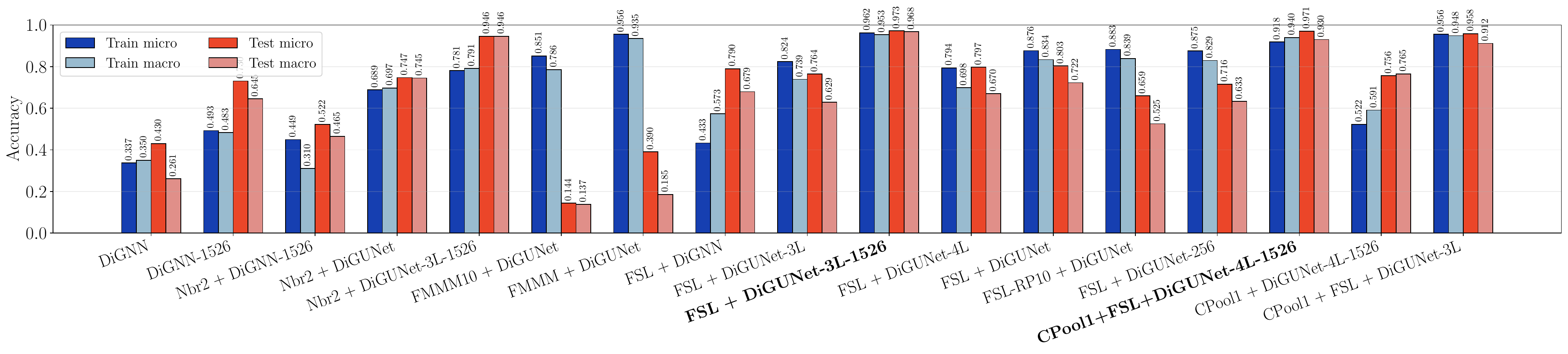}
    \vspace{-0.3in}
    \caption{Node-labeling results for the BiRISC-V core. Configuration names follow the same rules as in Figure \ref{fig:ibex_lsre_bar}.}
    \label{fig:biriscv_lsre_bar}
    \vspace{-0.15in}
\end{figure*}

\begin{figure*}[t]
    \centering
    \includegraphics[width=0.70\textwidth]{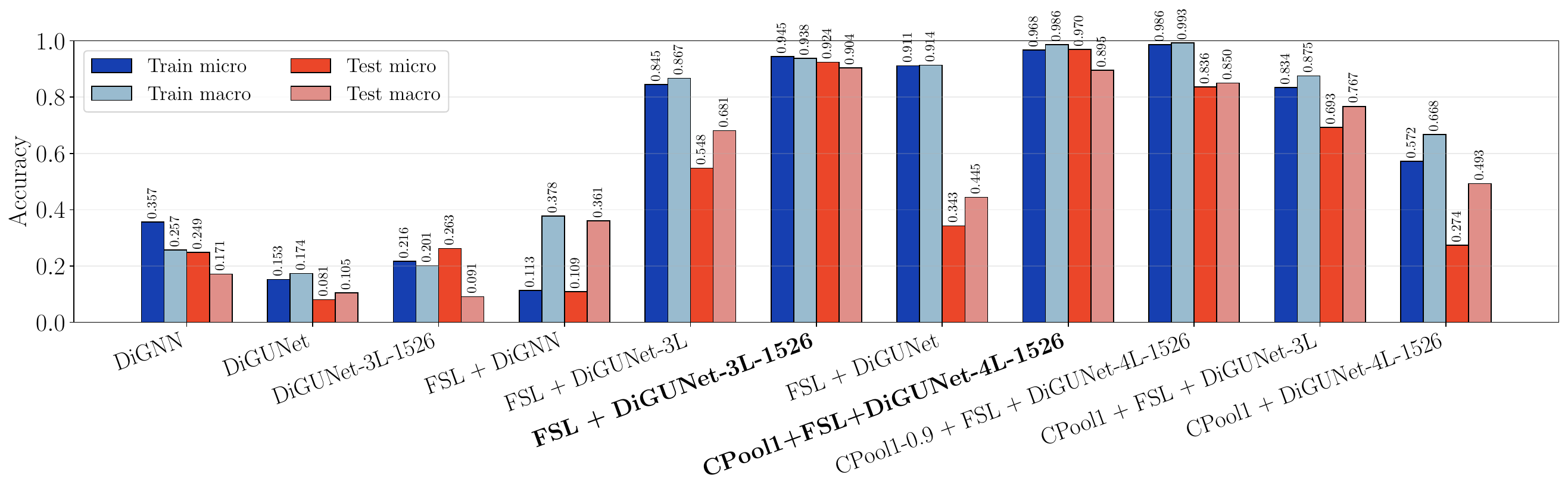}
    \vspace{-0.2in}
    \caption{Node-labeling results for the FabScalar1 core. ``CPool1-0.9'' is level-1 pooling with 0.9 Jaccard similarity signatures pooled. The rest of the configuration names follow the same rules as in Figure \ref{fig:ibex_lsre_bar}.}
    \label{fig:fabscalar1_lsre_bar}
    \vspace{-0.1in}
\end{figure*}

\begin{figure*}[t]
    \centering
    \begin{subfigure}[t]{0.32\textwidth}
        \centering
        \includegraphics[width=1.0\linewidth]{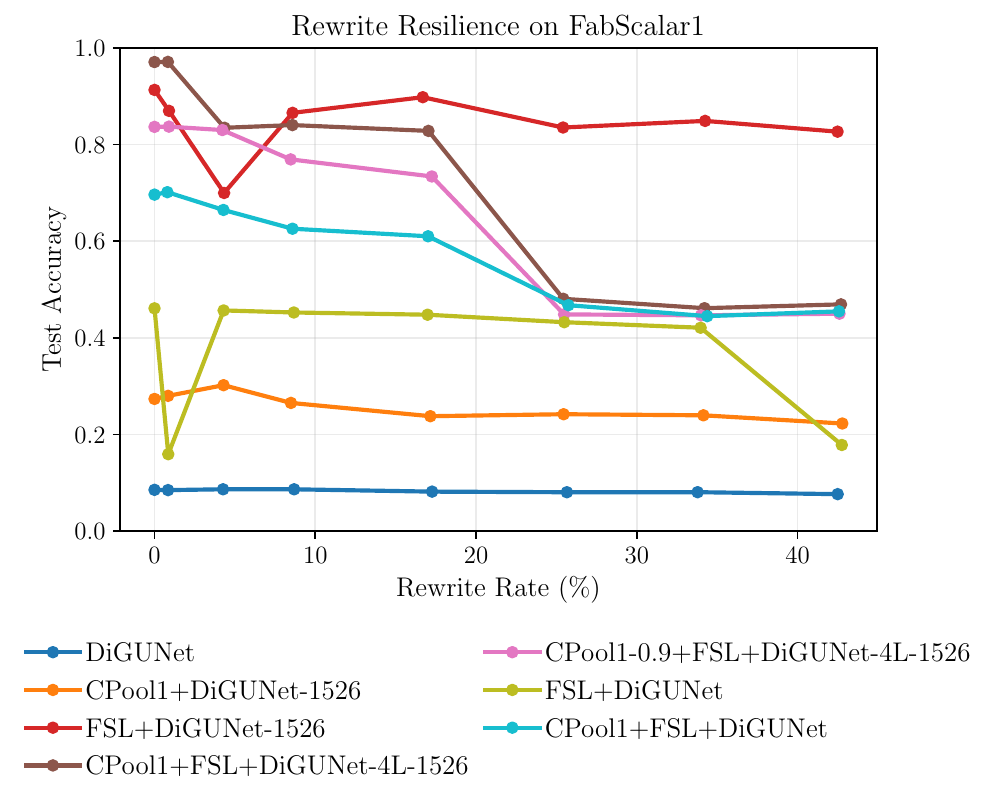}
        \vspace{-0.2in}
        \caption{FabScalar1}
    \end{subfigure}\hfill
    \begin{subfigure}[t]{0.32\textwidth}
        \centering
        \includegraphics[width=1.0\linewidth]{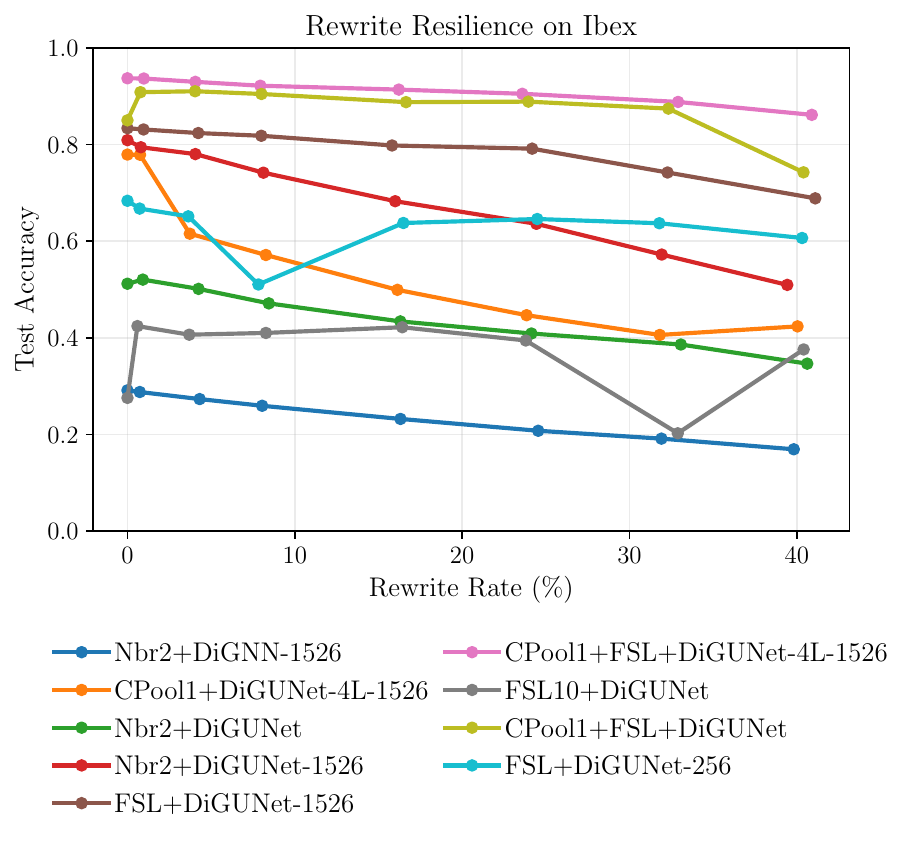}
        \vspace{-0.2in}
        \caption{Ibex}
    \end{subfigure}\hfill
    \begin{subfigure}[t]{0.32\textwidth}
        \centering
        \includegraphics[width=1.0\linewidth]{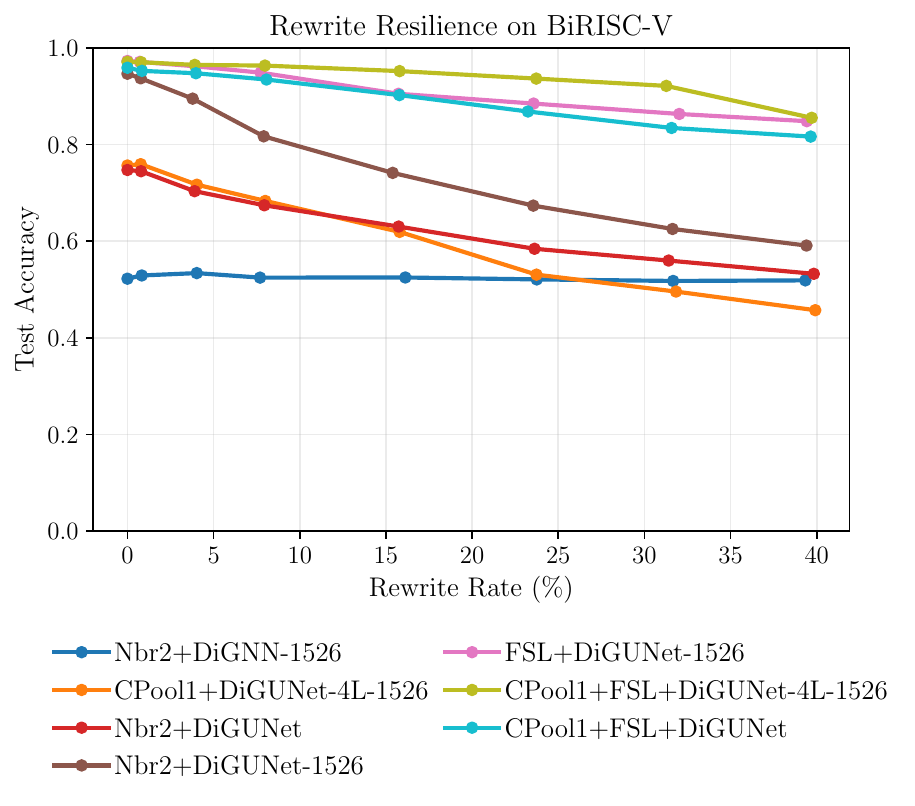}
        \vspace{-0.2in}
        \caption{BiRISC-V}
    \end{subfigure}
    \vspace{-0.15in}
    \caption{Test accuracy versus rewrite rate $r$ for different models on the three cores.}
    \vspace{-0.1in}
    \label{fig:rewrite_bar}
\end{figure*}

\begin{figure}
    \centering
    \includegraphics[width=\linewidth]{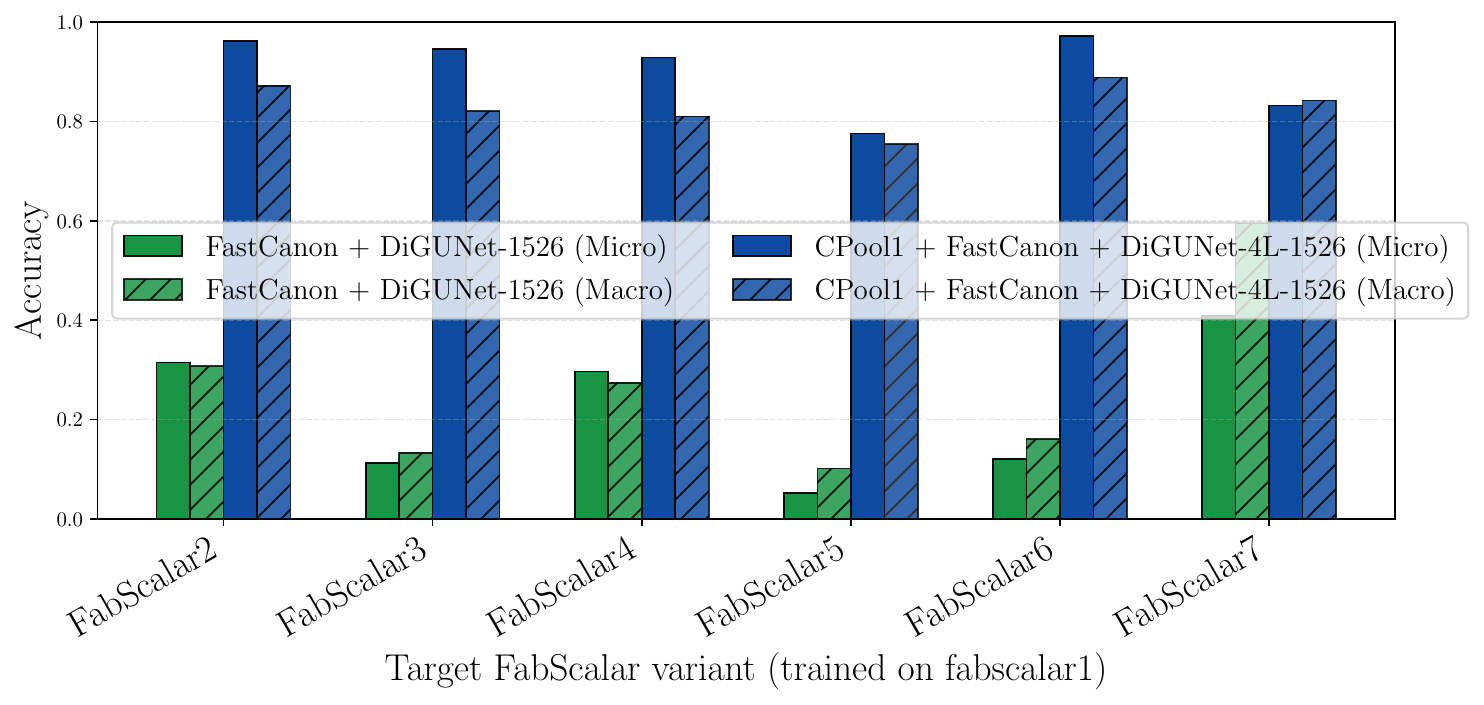}
    \vspace{-0.3in}
    \caption{Transfer learning results.}
    \label{fig:fabscalar1_transfer_bar}
    \vspace{-0.3in}
\end{figure}

\section{Experiments} \label{sec:exp}

\textbf{Experimental Setup}.
An Ubuntu 22.04 machine with a Threadripper 2970WX CPU, 68GB of RAM, with an NVIDIA RTX 3070 Ti GPU were used for tests. Models were implemented in \texttt{PyTorch Geometric} \cite{pyg} and trained with neighborhood-based mini-batching to handle large graphs and replicated layout views. Optimization used Adam and cross-entropy node-label supervision. 

\textbf{Processors Netlist Benchmarks}.
Table \ref{tab:core_class_counts} shows our large processor benchmark circuits. The Ibex \cite{ibex} and BiRISC-V \cite{biriscv} cores are smaller in-order cores. We used the FabScalar framework \cite{choudhary2011fabscalar} to generate seven large out-of-order superscalar processor netlists with varying pipeline depths and microarchitectural parameters (see \cite{fabscalar_makefile}) ranging from 0.72 to 3.2 million graph nodes (corresponding to about half as many primitive gates). Labels were derived manually from the original Verilog module hierarchy (20 classes for the FabScalar cores and 9 and 7 for the Ibex and BiRISC-V). All cores were synthesized using Yosys to the NanGate45nm cell library \cite{nangate45nm} with memory blocks mapped to SRAM array black boxes.

\textbf{Parameters}. Table \ref{tab:model_sizes} summarizes the model sizes for our DiGNN and DiGUNet models varied across different node feature sizes. Learning rate was $10^{-4}$. 300 epochs were used for the smaller Ibex and BiRISC-V cores, and 100 epochs for the larger FabScalar cores. For layout augmentation, we used 16 anchor points for FSL and default parameters for FMMM. Batch size (seed nodes in neighborhood sampler) for smaller cores was 10,000 for the smaller two cores, and 30,000 for the FabScalar except when using larger 1526-dimensional models for which it was 5000.

\textbf{Evaluation Metrics}. Across all benchmarks, we report node-level classification (micro) accuracy, defined as the fraction of nodes whose predicted module or operator label matches the ground truth. For the processor benchmarks, this metric reflects architectural module recovery at graph node granularity. We additionally report class-macro accuracy, which is the average of per-class accuracies and therefore exposes failures on small architectural classes that are hidden by overall micro accuracy.

\textbf{Processor-Scale Results}. Figure~\ref{fig:biriscv_lsre_bar}, Figure~\ref{fig:ibex_lsre_bar} and Figure~\ref{fig:fabscalar1_lsre_bar} summarize the results for the three processor benchmarks. These plots compare flat baselines, layout-augmented directional GNNs, and the circuit-pooled variants. We see that the baseline small DiGNN models (5 layers, 128 hidden dimensions) struggle to achieve satisfactory accuracy even on the training set and the smaller cores, achieving generally the lowest performance across the board. Increasing the hidden dimensions of the DiGNN to 1526 improves performance on the smaller cores (13.8\% to 37\% on the Ibex, 26\% to 64\% on the BiRISC-V). Addition of nbr2 features did not consistently improve performance. The DiGUNet performs better than the DiGNN overall on the two smaller cores. DiGUNet with 1526 hidden dimensions performs the best absent layout augmentation. Layout augmentation with single FMMM layouts produced overfitting (with high train accuracy but low test accuracy). FMMM replication by 10 did not alleviate this. Overall, FSL augmentation with high dimensional DiGUNets performed the best across all three cores achieving 81\%, 97\%, and 90\% macro test accuracy with the Ibex, BiRISC-V, and FabScalar1 respectively. Level-1 circuit pooling did not diminish these results significantly (as expected from the high oracle accuracy per Table \ref{tab:pooling_stats}), but did in many cases trade macro accuracy for a higher micro accuracy (i.e., accuracy on smaller classes gets punished in favor of larger classes due to pooling).

\textbf{Circuit-Pooling Analysis}. Table~\ref{tab:pooling_stats} isolates the pooling construction itself. The conservative disjoint level-1 pooling remains highly faithful to the original primitive labels on all three cores, whereas the more aggressive overlapping level-2 construction compresses further but loses too much architectural label information to be useful as a main evaluation path. For this reason, level-2 pooling was not included in the final training matrix. Level-1 pooling produced graphs that were about 8-26\% the size of the original, with oracle accuracies above 94\% on all three cores. The actual projected accuracy of the trained model on the original node-labeling task was generally within 5-10\% of the oracle. Pooling, on the other hand, reduced epoch runtime by 57$\times$ for instance on the FabScalar1 core at minimal loss of accuracy. 

\textbf{Rewriting}. Figure~\ref{fig:rewrite_bar} shows rewrite resilience where a model trained on the baseline circuit is evaluated on the same circuit where $r$-percent of the AND/OR/NAND/NOR gates in it have been rewritten with simple inverter absorption and production rules. We see a general expected reduction in accuracy as rewrite rate increases, albeit the circuit pooling schemes show more resilience on the Ibex and BiRISC-V cores.

\textbf{Transfer Learning}. Figure~\ref{fig:fabscalar1_transfer_bar} shows transfer learning results where a model trained on the FabScalar1 core is evaluated on other FabScalar variants. The cores share the same underlying microarchitecture but differ in pipeline depth and other parameters so can have highly different node counts (see Table \ref{tab:core_class_counts}). We see that circuit pooling interestingly dramatically improves transfer performance. We suspect this to be due to the pooling away of lower-level combinational detail that is more likely to differ across cores, while retaining higher-level architectural structure that is shared.

\textbf{Backwards Compatibility}. We generated 20 benchmark circuits of random small 5-operator DAGs (adders, multipliers, comparators, logical operations) with sizes ranging from 328 to 4380 nodes to verify that the proposed layout and pooling enhancements do not degrade performance on the traditional GNN-RE setting. We found the DiGUNet to in fact outperform similarly sized DiGNNs absent nbr2 features (71\% vs 58\% macro test accuracy). With nbr2 features both models performed similarly ($\sim$85\%). Layout augmentation in fact increased the nbr2+DiGUNet accuracy to $\sim$90\%.

\vspace{-0.1in}
\section{Conclusion} \label{sec:conc}
In this work we explored how to scale GNN-based reverse engineering to large processor-scale netlists. We were able to showcase that the performance of GNN-based RE on these cases can be improved using three novel enhancements: first, using directional Graph U-Nets that can learn graph poolings that simplify away small graph details that may not be necessary for architectural classification. Second, augmenting the graph with graph layout features, using our proposed fast structurally grounded layout algorithm. Third, using circuit pooling procedures that merge low-level combinational gates into supernodes for faster higher-level learning tasks. Our best pipeline improved accuracy from 24\% to 97\% on a $\sim$1 million node circuit graph with our circuit pooling achieving a 57$\times$ reduction in training epoch time as well as achieving better transfer learning and in some cases better rewrite resilience.

\newpage
{
\bibliographystyle{acm}
\bibliography{mybiblio}
}

\end{document}